\documentclass[runningheads]{llncs}

\usepackage[T1]{fontenc}
\usepackage{amsmath}
\usepackage{amssymb}
\usepackage[expansion=false]{microtype} %
\usepackage[scaled=.92]{helvet} %
\usepackage{graphicx}
\usepackage{booktabs}
\usepackage{array}
\usepackage{xcolor}
\usepackage{xurl} %
\usepackage{hyperref}
\usepackage[capitalize]{cleveref} %
\crefname{section}{Sect.}{Sects.}
\crefname{appendix}{Appendix}{Appendices}
\usepackage{tikz}
\usetikzlibrary{positioning,arrows.meta,shadows}
\usepackage{multirow}
\definecolor{linkblue}{HTML}{0071BC}
\newcolumntype{N}[1]{>{\raggedleft\arraybackslash}p{#1}} %
\hypersetup{colorlinks=true, citecolor=linkblue, linkcolor=linkblue, urlcolor=linkblue}

\usepackage{xspace}

\newcommand{\sN}{\mathbb{N}}

\newcommand{\gB}{\mathcal{B}}
\newcommand{\gC}{\mathcal{C}}
\newcommand{\gP}{\mathcal{P}}
\newcommand{\gQ}{\mathcal{Q}}

\newcommand{\gS}{\mathcal{S}}
\newcommand{\gV}{\mathcal{V}}
\newcommand{\vx}{\mathbf{x}}
\newcommand{\set}[1]{\left\{#1\right\}}
\newcommand{\nomvx}{\vx^\star}
\newcommand{\nomy}{y^\star}
\newcommand{\eball}{\gB_0^{\epsilon}(\nomvx)}

\newcommand{\argtop}[1]{\mathop{\mathrm{arg\,top}\mbox{-}#1}\limits}

\newcommand{\fbone}{\mbox{\textsc{FocusBranch}}\xspace}
\newcommand{\tool}{\mbox{\textsc{FocusBranch}~2}\xspace}
\newcommand{\calzone}{\textsc{Calzone}\xspace}
\newcommand{\coverd}{\textsc{CoVerD}\xspace}
\newcommand{\abcrown}{$\alpha,\!\beta$-\textsc{CROWN}\xspace}

\definecolor{figindigo}{HTML}{483E8C}
\definecolor{figblue}{HTML}{1B76D2}
\definecolor{figsalmon}{HTML}{DC8969}
\tikzset{fig/.style={font=\sffamily\footnotesize, line width=0.4pt, >={Stealth[length=3.6pt]}}}
\newcommand{\file}[1]{{\ttfamily\scriptsize #1}}

\newif\ifcomments
\commentsfalse

\begin{document}

\title{\tool: Fast Few-Pixel Robustness Verification on GPUs}
\titlerunning{\tool}
\author{Renwei Deng \and Yang He \and Linyi Li}
\authorrunning{R. Deng et al.}
\institute{Simon Fraser University, Burnaby, Canada}

\maketitle

\begin{abstract}
Changing a few pixels can be enough to flip an image classifier's prediction.
Proving that no such perturbation exists is
a combinatorial problem: even for five pixels, an MNIST image has over $10^{12}$ sets of pixels to rule out.
\fbone tackles this
problem by branch-and-bound over \emph{nodes}, i.e., sets of perturbed images, and verifies more instances than earlier tools.
However, its evaluation took hundreds of GPU-hours and still left 12\% of the instances unresolved.
We present \tool, a re-engineered implementation that accelerates every stage of the verification process.
(1) For searching nodes, it vectorizes the generator of covering blocks on the GPUs, and uses an Apriori join for building the next level of concrete nodes, which reduces the complexity from quadratic to almost linear.
(2) For bounding nodes, it uses two fused kernels that read the coefficients of affine bounds only once, one for $\ell_0$ concretization and one for ReLU back-substitution. It also adopts existing techniques, namely
sparse back-substitution, pruning of stable neurons, and interval bounds.
(3) For solving the remaining hard nodes, it splits their input boxes, which considerably reduces the reliance on a mixed-integer programming solver.
On the same benchmark and GPU type, \tool verifies all instances that \fbone does,
8.2$\times$ faster in total running time.
Among the 389 instances left unresolved by \fbone, \tool verifies 218 and refutes 29.

\end{abstract}

\section{Introduction}\label{sec:intro}

Small perturbations to an image can flip the prediction of a neural network~\cite{szegedy2014intriguing,goodfellow2015explaining}.
Few-pixel attacks modify only a handful of pixels, while allowing each of them to change arbitrarily within the valid range~\cite{su2019onepixel,croce2019sparse}.
Real-world stickers~\cite{eykholt2018robust}, dust, or a few broken sensor pixels affect images in the same way: they touch few pixels, but change them a
lot.
An attack can show that an input is vulnerable, but the failure of an attack does not establish robustness.
To rule out all such perturbations, we must prove that every image within the $\ell_0$ ball $\eball$ around the input $\nomvx$ keeps
its label, for a \emph{budget} of $\epsilon$ pixels.

Such a proof is hard to find because the $\ell_0$ ball is not convex. It is the union of $\binom{V}{\epsilon}$ boxes, one for
each set of $\epsilon$ pixels among the $V$ pixels of the image. Most verifiers for neural
networks~\cite{wang2021beta,brix2023vnncomp} are built for convex input regions, such as $\ell_\infty$
balls. A linear relaxation of the whole $\ell_0$ ball is too loose for larger budgets~\cite{deng2026focusbranch}, and
checking the boxes one by one is out of reach beyond three pixels: an MNIST image has $2.4 \times 10^{12}$ sets of five.

Recent verifiers work between these two extremes. \calzone~\cite{calzone} and \coverd~\cite{coverd} use \emph{covering
designs}~\cite{gordon1995covering}, i.e., collections of larger pixel sets, the \emph{blocks}, such that every set of $\epsilon$ pixels lies in at least one of them.
They check each larger set with an incomplete verifier, and split those that fail by another covering design.
\fbone~\cite{deng2026focusbranch} generalizes this idea to branch-and-bound over \emph{nodes}. A node consists of a \emph{focus set} of pixels
and a \emph{level}~$l$, and stands for all images in the ball that change at most $\epsilon-l$ pixels outside the focus set. A node that cannot be proven is branched in one of two ways. \emph{Super branching} refines the focus set by a covering design, as the earlier verifiers do. \emph{Concrete branching} applies to \emph{concrete nodes}, whose focus sets cannot be refined as they have only $l$ pixels. It moves on to their \emph{upper shadow}, i.e., to all sets with one more pixel, at level $l+1$. A concrete node that stays unproven at level~$\epsilon$ goes to a solver for mixed-integer linear programming (MILP).

For every image, \fbone samples nodes to pick the cheapest search.
On a benchmark of 13 networks for MNIST~\cite{lecun1998mnist},
Fashion-MNIST~\cite{xiao2017fashion} and CIFAR-10~\cite{krizhevsky2009cifar}, it verifies 88\% of the \emph{instances} (i.e., triples of network, budget and image) without a known
counterexample, more than \coverd and an improved version of \coverd~\cite{shapira2026tight}.

Although \fbone cuts the per-instance time limit from up to five hours~\cite{calzone,coverd,shapira2026tight} to half an hour, it is still expensive to run.
At budgets of three to six pixels, its evaluation took over 400 GPU-hours on NVIDIA H100s, and still left the other 12\% of these instances unresolved.
This cost limits the use of such a verifier in practice, where many runs are required.
For example, comparing two networks, or checking a network again after retraining, requires verifying hundreds of images at several budgets.

In this paper, we present \tool,\footnote{Our code is available at \url{https://github.com/simpl-group/FocusBranch}.} a re-engineered version of \fbone~\cite{deng2026focusbranch} that makes such studies much cheaper.
On the same benchmark and GPU type, it verifies 95\% of the instances instead of 88\%. It is 8.2$\times$ faster in total on the instances that both tools verify, and it verifies or refutes 63\% of those that \fbone left unresolved (\cref{sec:eval}).

\tool keeps the algorithm of \fbone up to small changes, and most of our contributions are engineering:

\begin{itemize}
  \item \emph{Searching nodes.} We vectorize the generator of covering blocks on the GPUs, making it over 150$\times$ faster, which removes a bottleneck of \fbone. We also use an Apriori join~\cite{agrawal1994apriori} to build the next level of concrete nodes in almost linear instead of quadratic time (\cref{sec:search}).
  \item \emph{Bounding nodes.} Two fused kernels read the coefficients of affine bounds only once, one for $\ell_0$ concretization and one for ReLU back-substitution. We combine them with sparse back-substitution, pruning of stable neurons, and interval bounds, which are known from other verifiers.
    As a result, bounding a node becomes about 3--18$\times$ faster on the 12 measured networks, and the bounds become tighter on deep fully connected networks (\cref{sec:bounds}).
  \item \emph{Solving hard nodes.} Before a node of level~$\epsilon$ that stays unproven goes to MILP, \tool splits its input box and bounds the pieces (\cref{sec:bounds}). On the instances that both tools verify, only four nodes still need MILP, instead of 98,805.
  \item \emph{Extending and reusing the tool.} The code is organized in layers with small interfaces, so that a network, a bound, or a solver can be added in one place.
    The fast code paths are tested against simple ones, and other verifiers can reuse the kernels (\cref{sec:architecture}).
\end{itemize}

\section{Background: The \fbone Algorithm}\label{sec:background}

\paragraph{Few-pixel robustness.}
A classifier $f$ maps an image of $V$ pixels to class scores. Each pixel has $C$ channels, and their valid values form
a box. Fix an image $\nomvx$ with label $\nomy$ and a budget $\epsilon\in\sN$. The ball $\eball$ holds every image that
differs from $\nomvx$ in at most $\epsilon$ pixels, each with any value in its box. The classifier is
\emph{robust} at $\nomvx$ if every margin $f_{\nomy}-f_y$, $y\neq\nomy$, stays positive on the whole ball.

\paragraph{Nodes.}
\fbone covers the ball with \emph{nodes}. A node $(\gS,l)$ pairs a \emph{focus set} $\gS\subseteq\gV=\set{1,\dots,V}$ with
a \emph{level} $l\le\min(|\gS|,\epsilon)$, and its \emph{size} is $|\gS|$. The node stands for the images of $\eball$ that change at most $\epsilon-l$ pixels outside $\gS$. In
other words, the node reserves $l$ of the $\epsilon$ changes for its focus set. A node shrinks if $\gS$ shrinks or $l$ grows,
and a node of level $\epsilon$ changes pixels of $\gS$ only. Every level has an \emph{initial node} that corresponds to the whole ball:
$(\emptyset,0)$ at level~0, and $(\gV,l)$ at every level $l>0$. Proving one of them suffices to prove that $f$ is robust at~$\nomvx$.

\paragraph{Branching.}
For every node, \fbone computes lower bounds of the margins over its images. If all are positive, the node is \emph{proven}, otherwise \emph{unknown}. Those unknown nodes are further branched into smaller ones with tighter bounds, until all are proven or a counterexample is found. A \emph{super node} ($|\gS|>l$) is refined
with a covering design $\gC(\gS,k,l)$: a collection of $k$-subsets of $\gS$, the blocks, such that every $l$-subset of $\gS$ lies in some block~\cite{gordon1995covering}. Its children $(\gS',l)$, one per block $\gS'$ (where $|\gS'|<|\gS|$), together cover the parent's images and nothing else. A \emph{concrete node} ($|\gS|=l$) cannot shrink at its level, so it is branched into its \emph{upper
shadow}, i.e., all nodes of level $l+1$ with one more pixel.
A concrete node of level $l+1$ has $l+1$ parents, since dropping any of the pixels from its focus set gives a concrete node of level~$l$. A parent contains all images of its children, so if one parent is proven, so are its children. \fbone therefore branches a whole level of unknown concrete nodes at once and keeps only the children whose parents are all unknown. Unknown concrete nodes of level $\epsilon$ go to MILP~\cite{tjeng2019mip}.

A search starts in one of two ways. \emph{Super branching} from level $l>0$ starts at the initial node $(\gV,l)$. Its first refinement is a \emph{covering verification design} (CVD)~\cite{coverd}. \coverd derives it from the covering of a finite geometry~\cite{gordon1995covering} by mapping the pixels to random points of the geometry
and keeping only these points in each block. The blocks of a CVD therefore have different sizes. \emph{Concrete branching} from level $l$ starts by bounding all $\binom{V}{l}$ concrete nodes of the level.
In both cases, the unknown concrete nodes are then branched into the next level, as long as their level is less than~$\epsilon$.

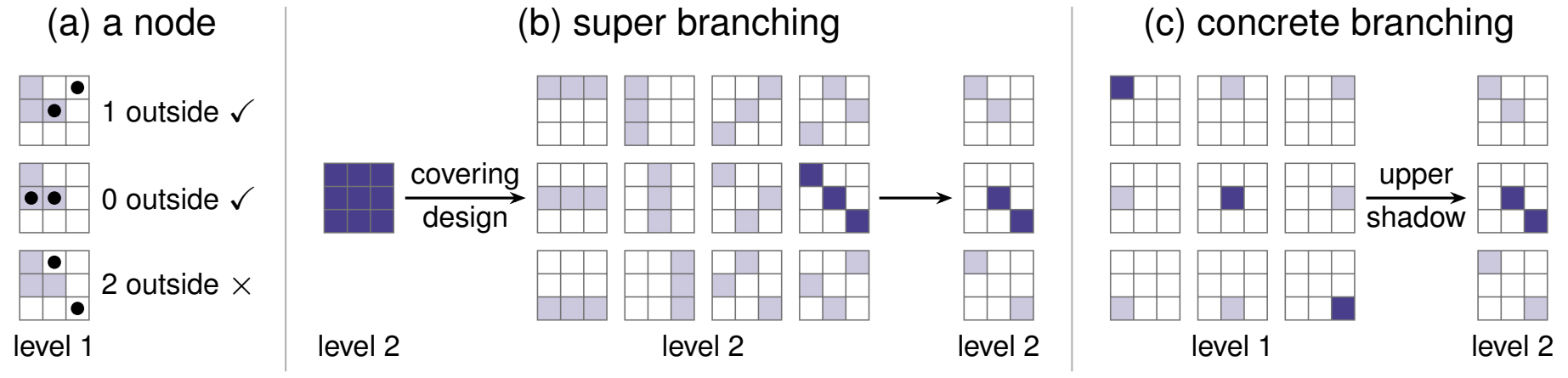
\begin{figure}[t]
\centering
\begin{tikzpicture}[fig, x=1mm, y=1mm,
  pics/im/.style args={#1/#2/#3}{code={
    \edef\cells{#2}\ifx\cells\empty\else\foreach \i in \cells { \fill[#1] ({1.8*mod(\i,3)},{-1.8*floor(\i/3)}) rectangle ++(1.8,-1.8); }\fi
    \draw[black!55, line width=0.3pt] (0,0) rectangle (5.4,-5.4) (1.8,0) -- (1.8,-5.4) (3.6,0) -- (3.6,-5.4) (0,-1.8) -- (5.4,-1.8) (0,-3.6) -- (5.4,-3.6);
    \edef\cells{#3}\ifx\cells\empty\else\foreach \i in \cells { \fill ({1.8*mod(\i,3)+0.9},{-1.8*floor(\i/3)-0.9}) circle[radius=0.52]; }\fi }},
  flow/.style={->, line width=0.6pt}, lab/.style={align=center, font=\sffamily\scriptsize, inner sep=1.5pt}, title/.style={anchor=base, inner sep=0pt}]
  \colorlet{unk}{figindigo}\colorlet{prv}{figindigo!28}
  \node[title] at (8.7,3.2) {(a) a node};
  \foreach \y/\d/\t in {0/{4,2}/{1 outside~\checkmark}, -6.8/{3,4}/{0 outside~\checkmark}, -13.6/{1,8}/{2 outside $\times$}} {
    \pic at (0,\y) {im={prv/{0,3,4}/\d}}; \node[anchor=west, font=\sffamily\scriptsize, inner sep=0pt] at (6.3,\y-2.7) {\t}; }
  \node[lab, anchor=north] at (2.7,-19.6) {level 1};
  \draw[black!30] (20.7,5.4) -- (20.7,-23);
  \begin{scope}[xshift=23.7mm]
    \node[title] at (27.6,3.2) {(b) super branching};
    \pic at (0,-6.8) {im={unk/{0,...,8}/{}}};
    \draw[flow] (6.3,-9.5) -- node[lab, above] {covering} node[lab, below] {design} (15.7,-9.5);
    \foreach \c/\r/\s in {0/0/{0,1,2},0/1/{3,4,5},0/2/{6,7,8}, 1/0/{0,3,6},1/1/{1,4,7},1/2/{2,5,8}, 2/0/{2,4,6},2/1/{0,5,7},2/2/{1,3,8}, 3/0/{1,5,6},3/2/{2,3,7}} {
      \pic at (16.6+6.8*\c,-6.8*\r) {im={prv/\s/{}}}; }
    \pic at (16.6+20.4,-6.8) {im={unk/{0,4,8}/{}}};
    \draw[flow] (43.2,-9.5) -- (48.9,-9.5);
    \pic at (49.8,0) {im={prv/{0,4}/{}}}; \pic at (49.8,-6.8) {im={unk/{4,8}/{}}}; \pic at (49.8,-13.6) {im={prv/{0,8}/{}}};
    \foreach \x in {2.7,29.5,52.5} { \node[lab, anchor=north] at (\x,-19.6) {level 2}; }
  \end{scope}
  \draw[black!30] (81.9,5.4) -- (81.9,-23);
  \begin{scope}[xshift=84.9mm]
    \node[title] at (17,3.2) {(c) concrete branching};
    \foreach \i in {1,2,3,5,6,7} { \pic at ({6.8*mod(\i,3)},{-6.8*floor(\i/3)}) {im={prv/\i/{}}}; }
    \foreach \i in {0,4,8} { \pic at ({6.8*mod(\i,3)},{-6.8*floor(\i/3)}) {im={unk/\i/{}}}; }
    \draw[flow] (19.9,-9.5) -- node[lab, above] {upper} node[lab, below] {shadow} (27.7,-9.5);
    \pic at (28.6,0) {im={prv/{0,4}/{}}}; \pic at (28.6,-6.8) {im={unk/{4,8}/{}}}; \pic at (28.6,-13.6) {im={prv/{0,8}/{}}};
    \node[lab, anchor=north] at (9.5,-19.6) {level 1}; \node[lab, anchor=north] at (31.3,-19.6) {level 2};
  \end{scope}
\end{tikzpicture}
\caption{Nodes on a toy image with $3\times3$ pixels and a budget of $\epsilon=2$. (a) A node of level $l=1$ whose focus set (shaded) has
three pixels. It stands for the images that change at most $\epsilon-l=1$ pixel outside the focus set. Dots mark changed pixels. (b,\,c) Two
searches. Dark focus sets belong to unknown nodes, and light ones to proven nodes. Both searches leave only one pair of pixels to the complete check: a MILP
solver in \fbone, and input splitting before MILP in \tool.}
\label{fig:toy}
\end{figure}

\paragraph{An example.}
\Cref{fig:toy} shows both ways on a toy image with $3\times3$ pixels and a budget of two, where a counterexample may change any
of $\binom{9}{2}=36$ pairs of pixels. Super branching from level~2 covers these pairs with twelve blocks of three pixels: the rows, the columns, and the diagonals, which continue on the opposite side where they leave the image. Eleven blocks are proven, and with them 33 pairs. The last block is refined into its three pairs, two of which are proven. Concrete branching from level~1 bounds one node per pixel, which reserves one change for this pixel and leaves the other free. If it is proven, so is every pair with the pixel. Only the pairs of the three unknown pixels are left for level~2.

\paragraph{Bounding a node.}
\fbone bounds a node by \emph{back-substitution}~\cite{deeppoly}, which the CROWN family of verifiers~\cite{lirpa,alphacrown} calls backward bound propagation. Layer by layer, it computes an affine lower and upper bound of every \emph{pre-activation neuron} (e.g., the input of a ReLU) in terms of the image~$\vx$. It then \emph{concretizes} them, i.e., minimizes the lower and maximizes the upper bound over the node. These concrete bounds define the linear relaxation of the ReLU for this node, which the next layers build on. Its upper bound is the line between the two end points, and its lower bound is zero or the identity, whichever leaves the smaller area~\cite{crown,deeppoly}. Finally, the margins get lower bounds in the same way.

The concretization over a node has a closed-form solution for any affine function $w^\top\vx+b$. Here, we show the formula for a lower bound (the upper bound is analogous). Let $h^+_{i,c}\ge0$ and $h^-_{i,c}\le0$ be the signed distances from $\nomvx_{i,c}$ (pixel~$i$ in channel~$c$) to the upper and lower ends of the range of $\vx_{i,c}$. The \emph{contribution}
\[
  \Delta_i=\sum_c\max\bigl(-w_{i,c}h^+_{i,c},\,-w_{i,c}h^-_{i,c}\bigr)\ge0
\]
of pixel~$i$ is the most that this pixel alone can lower the bound. The worst image of the node changes the $l$ pixels (set $\gP$) from the focus set with the largest contributions, and then the $\epsilon-l$ pixels (set $\gQ$) with the largest contributions among all others. The minimum over the node is therefore given by
\begin{equation}\label{eq:concretize}
  w^\top\nomvx+b-\!\!\sum_{i\in\gP\cup\gQ}\!\!\Delta_i,\qquad \gP=\argtop{l}_{i\in\gS}\,\Delta_i,\qquad \gQ=\argtop{(\epsilon-l)}_{i\in\gV\setminus\gP}\,\Delta_i,
\end{equation}
where $\argtop{k}$ returns the $k$ indices with the largest values.

\paragraph{Planning.}
Search costs vary by orders of magnitude with the starting level and the block sizes, so \fbone plans every input before
branching. It bounds random nodes of different sizes and levels, and estimates their \emph{safe rate}, the fraction of nodes that the bound proves. A dynamic program over the node sizes then chooses the plan with the lowest estimated
time: the starting level, the CVD of the initial node, and a \emph{refinement size}~$k$ for every node size. An input whose lowest estimate exceeds the time limit by a margin is given up.

\section{Architecture and Usage}\label{sec:architecture}

\paragraph{Processes.}
\tool is implemented in Python on PyTorch~\cite{paszke2019pytorch}, with CUDA and Triton~\cite{tillet2019triton} kernels for the
node bounds. A run starts three kinds of processes, which communicate only by messages. The \emph{verifier} plans each input and schedules the
search. Each GPU gets a \emph{GPU worker}, which holds the network and the input's box of valid
values, bounds nodes, and runs super branching on its share of the blocks. The \emph{MILP workers} run
Gurobi~\cite{gurobi} on the unknown concrete nodes of level $\epsilon$. The search stops at the first counterexample.

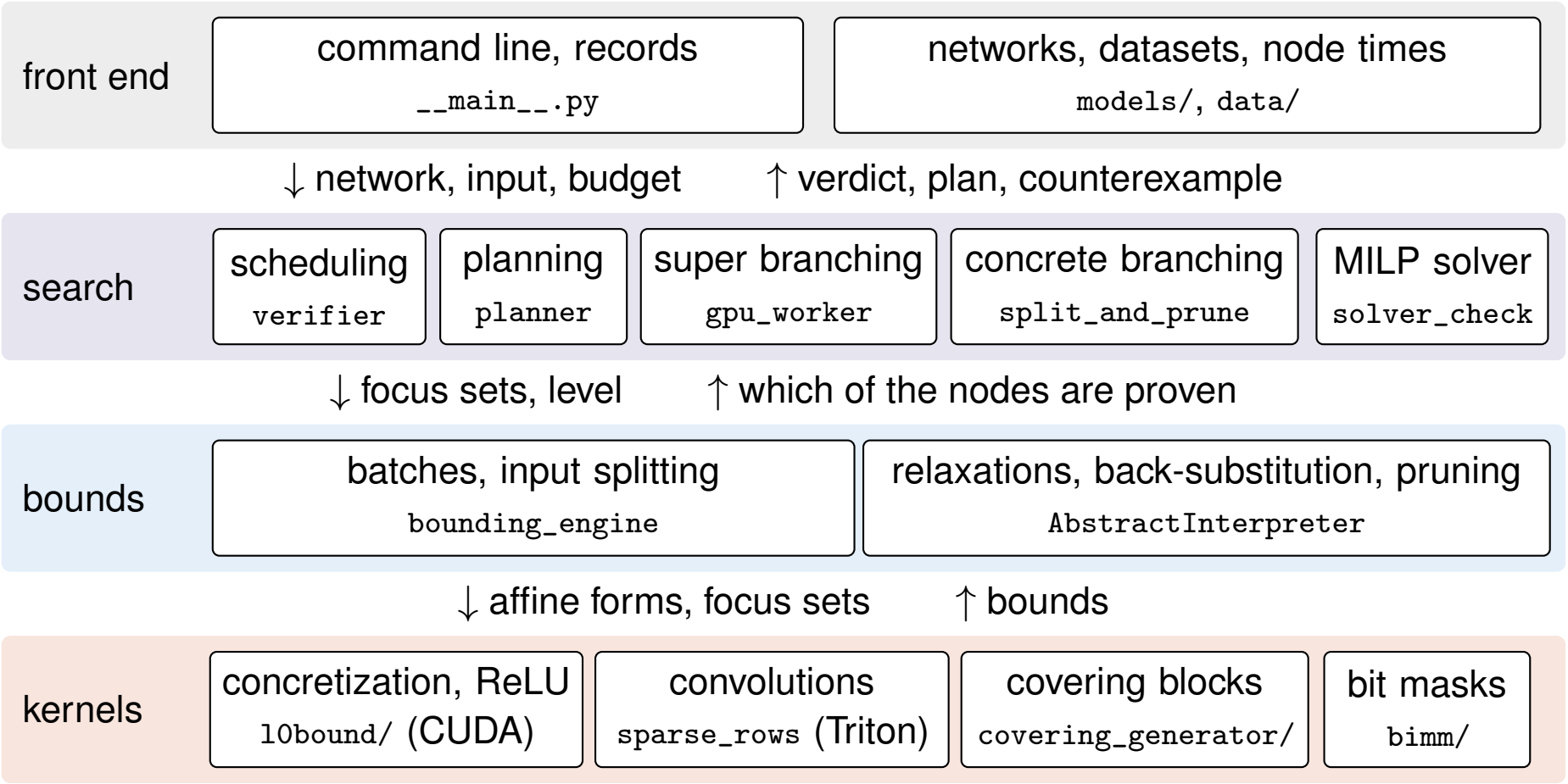
\begin{figure}[t]
\centering
\begin{tikzpicture}[fig,
  mod/.style={draw, rounded corners=1.5pt, align=center, inner sep=1.5pt, fill=white, minimum height=9mm},
  layer/.style={draw=none, rounded corners=2pt},
  name/.style={anchor=west, align=left},
  iface/.style={align=center}]
  \foreach \y/\lname/\c in {0/front end/black!7, 16.5/search/figindigo!14, 33/bounds/figblue!12, 49.5/kernels/figsalmon!22}
    { \fill[\c, rounded corners=2pt] (0mm,-\y mm) rectangle (122mm,-\y mm-11.5mm); \node[name] at (0.5mm,-\y mm-5.75mm) {\lname}; }
  \node[mod, text width=45mm] at (39.5mm,-5.75mm) {command line, records\\ \file{\_\_main\_\_.py}};
  \node[mod, text width=54mm] at (92.5mm,-5.75mm) {networks, datasets, node times\\ \file{models/}, \file{data/}};
  \node[mod, text width=15.5mm] at (24.8mm,-22.25mm) {scheduling\\ \file{verifier}};
  \node[mod, text width=13.5mm] at (41.5mm,-22.25mm) {planning\\ \file{planner}};
  \node[mod, text width=22mm] at (61.4mm,-22.25mm) {super branching\\ \file{gpu\_worker}};
  \node[mod, text width=26mm] at (87.6mm,-22.25mm) {concrete branching\\ \file{split\_and\_prune}};
  \node[mod, text width=17mm] at (111.6mm,-22.25mm) {MILP solver\\ \file{solver\_check}};
  \node[mod, text width=49mm] at (41.5mm,-38.75mm) {batches, input splitting\\ \file{bounding\_engine}};
  \node[mod, text width=52.5mm] at (94mm,-38.75mm) {relaxations, back-substitution, pruning\\ \file{AbstractInterpreter}};
  \node[mod, text width=28mm] at (30.8mm,-55.25mm) {concretization, ReLU\\ \file{l0bound/} (CUDA)};
  \node[mod, text width=26.5mm] at (60.1mm,-55.25mm) {convolutions\\ \file{sparse\_rows} (Triton)};
  \node[mod, text width=26mm] at (88.4mm,-55.25mm) {covering blocks\\ \file{covering\_generator/}};
  \node[mod, text width=15mm] at (111.2mm,-55.25mm) {bit masks\\ \file{bimm/}};
  \node[iface] at (61mm,-14mm) {$\downarrow$ network, input, budget \qquad $\uparrow$ verdict, plan, counterexample};
  \node[iface] at (61mm,-30.5mm) {$\downarrow$ focus sets, level \qquad $\uparrow$ which of the nodes are proven};
  \node[iface] at (61mm,-47mm) {$\downarrow$ affine forms, focus sets \qquad $\uparrow$ bounds};
\end{tikzpicture}
\caption{The code of \tool. Apart from the networks, data files and node times, which all layers can read, a layer only uses the layers below
it. The labels between the layers show what passes through their interfaces.}
\label{fig:code}
\end{figure}

\paragraph{Code structure.}
The code is organized in four layers (\cref{fig:code}). The \emph{front end} reads the command line, looks up the network and
the node times of the machine, and writes the results. The \emph{search} layer decides which nodes to bound and in what order.
Apart from the MILP encoding, it knows nothing about networks or relaxations: it hands a batch of focus sets and their level
to the layer below, and learns which of the nodes are proven. The \emph{bounds} layer turns such a batch into linear
relaxations, and the \emph{kernels} do the heavy computation.

Within the search layer, the planner is a set of pure functions from sampled safe rates and node times to a plan, so
plans can be computed and tested without a GPU. The messages between the processes are all defined, with their contents, in
one file. There are about 4,600 lines of Python and 650 of CUDA and C++.

\paragraph{Testing.}
A verifier with a bug can still print plausible verdicts, so we test \tool in three ways. (1) The fast code paths of \cref{sec:bounds,sec:search} are
compared with simple ones. (2) On small random networks, we sample images from random nodes and check that no margin is less than its bound, up to rounding.
(3) We test the bookkeeping of the search, e.g., that no covering block or unknown node gets lost, and that an image does not count as verified if a worker has failed.
More details are in \cref{sec:app-tool}.

\paragraph{Extension.}
\Cref{tab:extend} in the appendix shows our extension list. Networks and datasets are declared, not programmed: \tool
supports any feed-forward network of fully connected and convolutional layers with ReLU activations. A new bound is a change to one layer of the code. The interval bounds of
\cref{sec:bounds}, for instance, took about 30 lines in the bounds layer and a
command-line switch. Neither the search nor the planner changed, since the planner samples how often a bound proves nodes, and measures its cost.

\paragraph{Two parts are reusable.}
The concretization kernel returns the bound of \cref{eq:concretize} for any batch of
affine forms, so every verifier that works by back-substitution can use it. The vectorized generator of covering blocks (\cref{sec:search}) needs only PyTorch and NumPy, and serves any
algorithm that has to cover all pixel sets of a small size. \Cref{sec:python} calls both from Python.

\paragraph{Deployment.}
\tool runs on NVIDIA GPUs, and it needs CUDA~12.2 or later to compile the kernels. It also needs a Gurobi license for the MILP solver, and the refinement coverings from \coverd. When a network runs for the first time at a budget, \tool measures how long the GPU takes to bound a concrete node of each level, and caches these times for the planner. The batch size follows one rule: a batch holds 4,096 nodes, or fewer if their bounds would take more than 24\,GB of GPU memory, as on three CNNs of our benchmark.

\paragraph{Usage.}
A run names the network, the budget, the images and the resources:
\begin{verbatim}
python . --net afc5 -e 5 -s 0 -n 100 -g 4 -m 5 -to 1800 -o run1_
\end{verbatim}
This command verifies images 0--99 of the test set on the fully connected network afc5 at $\epsilon=5$, with 4 GPU workers, 5 MILP workers and a
30-minute time limit per image. \tool logs what each stage does (\cref{sec:run} shows an example), and writes a JSON file with a record per image: the
verdict, the time, the plan with its estimates, and the counterexample if there is one. Further options switch off parts of \tool for ablations (\cref{sec:app-tool}).

\section{Engineering the Search}\label{sec:search}

The search must supply the GPUs with nodes and avoid unnecessary ones. In \tool, (1) a vectorized generator creates the blocks on the GPUs,
and (2) a join builds the next level of concrete nodes in almost linear time. The speedup of each part compares \tool with and without it (\cref{tab:parts}).

\paragraph{A vectorized block generator.}
Super branching starts from the covering verification design (CVD) of \coverd~\cite{coverd} that the planner chose for the initial node. The CVD is derived from a finite geometry~\cite{gordon1995covering} and contains blocks of different sizes (\cref{sec:background}).
The number of blocks can be huge, up to 254 million on the instances that \tool verifies, so they are computed on the fly. They should arrive as fast as the GPUs can bound them. With the techniques of \cref{sec:bounds}, one H100 GPU bounds between 9 thousand and a million nodes per second, depending on the network (\cref{fig:nodes}). The generator of \fbone, however, supplies each worker with only 2.4--3.5 thousand blocks per second.

A block is easy to compute, because it consists of all pixels that solve a linear equation~\cite{gordon1995covering,coverd}.
On the toy image of \cref{fig:toy}, for example, every pixel has two coordinates, its row~$r$ and its column~$c$, and one of the diagonals has the equation $1+c+r\equiv0\pmod 3$. Any two pixels solve a common equation, so they share a block. For larger images and levels, the pixels get more coordinates, and the numbers modulo~3 are replaced by a larger finite field, such that any $l$ pixels solve a common equation. In some designs, a block has several equations.

\begin{figure}[t]
\centering
\begin{tikzpicture}[fig, x=1mm, y=1mm, s/.style={font=\sffamily\scriptsize, inner sep=0pt},
  pics/im/.style args={#1/#2}{code={
    \edef\cells{#2}\foreach \i in \cells { \fill[#1] ({1.8*mod(\i,3)},{-1.8*floor(\i/3)}) rectangle ++(1.8,-1.8); }
    \draw[black!55, line width=0.3pt] (0,0) rectangle (5.4,-5.4) (1.8,0) -- (1.8,-5.4) (3.6,0) -- (3.6,-5.4) (0,-1.8) -- (5.4,-1.8) (0,-3.6) -- (5.4,-3.6); }},
  pics/row/.style args={#1/#2/#3}{code={
    \edef\cells{#3}\foreach \v [count=\i from 0] in \cells { \ifnum\v=0 \fill[#1] (2.9*\i,0) rectangle ++(2.9,-#2); \fi \node[s] at (2.9*\i+1.45,-0.5*#2) {\v}; }
    \draw[black!55, line width=0.3pt] (0,0) rectangle (26.1,-#2); \foreach \i in {1,...,8} { \draw[black!55, line width=0.3pt] (2.9*\i,0) -- (2.9*\i,-#2); } }}]
  \colorlet{own}{figblue!38}\colorlet{oth}{black!14}
  \node[anchor=base] at (27.5,1.8) {\fbone: one by one on the CPU};
  \node[s, black!60, anchor=west] at (0,-1.6) {1+\textit{ac}+\textit{br}};
  \foreach \i in {0,...,8} { \node[s, black!60] at (13.5+2.9*\i+1.45,-1.6) {\i}; }
  \foreach \k/\e/\v/\b/\c in {0/{1+1\textit{c}+1\textit{r}}/{1,2,0,2,0,1,0,1,2}/{2,4,6}/own, 1/{1+1\textit{c}+2\textit{r}}/{1,2,0,0,1,2,2,0,1}/{2,3,7}/oth, 2/{1+2\textit{c}+2\textit{r}}/{1,0,2,0,2,1,2,1,0}/{1,3,8}/own, 3/{1+2\textit{c}+0\textit{r}}/{1,0,2,1,0,2,1,0,2}/{1,4,7}/oth} {
    \node[s, anchor=west] at (0,-6.6-6.6*\k) {\e};
    \pic at (13.5,-4.8-6.6*\k) {row={\c/3.6/\v}};
    \pic at (41.4,-3.9-6.6*\k) {im={\c/\b}}; }
  \foreach \k/\t in {0/{+\,\textit{r}},1/{+\,\textit{c}},2/{+\,\textit{r}}} { \draw[->] (26.55,-8.6-6.6*\k) -- node[s, right=1.5pt] {\t} (26.55,-11.2-6.6*\k); }
  \draw[->] (26.55,-28.4) -- (26.55,-31);
  \foreach \k/\t in {0/{to GPU},1/{dropped},2/{to GPU},3/{dropped}} { \node[s, anchor=west] at (47.8,-6.6-6.6*\k) {\t}; }
  \node at (27.5,-34.2) {2.4--3.5 thousand blocks per second};
  \begin{scope}[xshift=62.4mm]
    \node[anchor=base] at (29.8,1.8) {\tool: many at once on the GPU};
    \node[s, black!60, anchor=west] at (0,-1.6) {index 3\textit{a}+\textit{b}}; \node[s, black!60, anchor=west] at (13.8,-1.6) {1+\textit{ac}+\textit{br}};
    \foreach \i in {0,...,8} { \node[s, black!60] at (26.6+2.9*\i+1.45,-1.6) {\i}; }
    \foreach \k/\n/\e/\v/\b in {0/{2 = 3$\cdot$0+2}/{1+0\textit{c}+2\textit{r}}/{1,1,1,0,0,0,2,2,2}/{3,4,5}, 1/{4 = 3$\cdot$1+1}/{1+1\textit{c}+1\textit{r}}/{1,2,0,2,0,1,0,1,2}/{2,4,6}, 2/{6 = 3$\cdot$2+0}/{1+2\textit{c}+0\textit{r}}/{1,0,2,1,0,2,1,0,2}/{1,4,7}, 3/{8 = 3$\cdot$2+2}/{1+2\textit{c}+2\textit{r}}/{1,0,2,0,2,1,2,1,0}/{1,3,8}} {
      \node[s, anchor=west] at (0,-6.6-6.6*\k) {\n}; \node[s, anchor=west] at (13.8,-6.6-6.6*\k) {\e};
      \pic at (26.6,-3.3-6.6*\k) {row={own/6.6/\v}};
      \pic at (54.2,-3.9-6.6*\k) {im={own/\b}}; }
    \draw[line width=1.1pt] (26.6,-3.3) rectangle (52.7,-29.7);
    \node at (29.8,-34.2) {0.4--0.9 million blocks per second};
  \end{scope}
\end{tikzpicture}
\caption{Generating the blocks of the toy covering in \cref{fig:toy}(b) for one of two GPU workers. The blocks shown contain the pixels with $1+ac+br\equiv0\pmod 3$, where $r$ and~$c$ are the row and column of a pixel, counted from~0. The covering also has four blocks through pixel~0, which are not shown. Every table row lists the values of the left side at the nine pixels, and its zeros (shaded) form the block. Left: \fbone changes one coefficient per step and updates the
values. The process of a worker computes all blocks and drops those of the other worker. Right: \tool takes $a$ and $b$ from the block's index $3a+b$, so a worker computes only its own blocks, and many of them at
once. The rates are those of one of four workers on coverings of 784 pixels.}
\label{fig:blocks}
\end{figure}
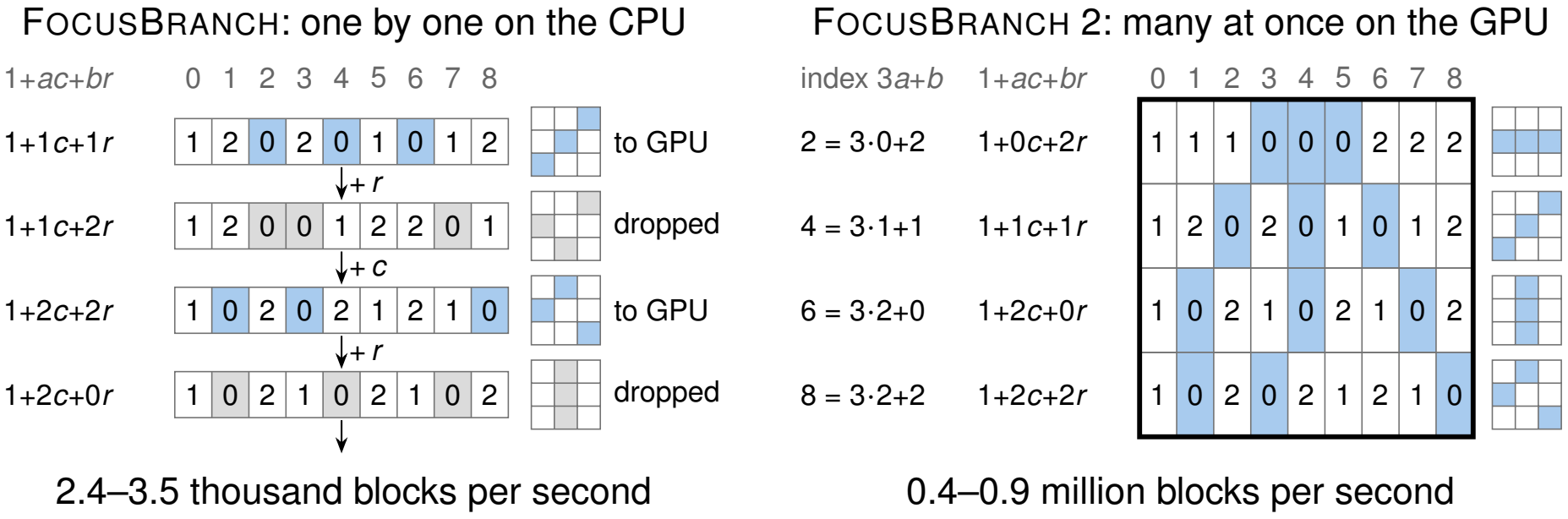

As bounding gets faster, the generator of \fbone becomes the bottleneck. It comes from \coverd~\cite{coverd} and runs on the CPU (\cref{fig:blocks}, left). It visits the equations in an order in which only one coefficient changes per step, so it can update the values of the last equation instead of computing them anew. This saves arithmetic, but every block has to wait for the one before. Moreover, each GPU worker has its own generator, a Python process that computes all blocks and passes on only the worker's share. More GPUs therefore hardly help.

In contrast, \tool \emph{indexes} all blocks, and each block is computed directly from its index. In \cref{fig:blocks} (right), for example, the index $6=3\cdot2+0$ stands for the equation with the coefficients $a=2$ and $b=0$. In general, the coefficients are the digits of the index in base~$q$, where $q$ is the number of elements of the finite field.
A GPU worker can therefore compute 4,096 blocks of its share at once. It turns their indices into the coefficients of 4,096 equations, evaluates every equation at every pixel, and collects for each block the pixels where the value is zero.
The finite field has its own addition and multiplication, which differ from those of ordinary numbers, so both are looked up in small $q\times q$ tables.
The blocks are thus created on the GPU that bounds them, and no worker spends time on the blocks of another worker. On four H100 GPUs, each worker now gets 0.4--0.9 million blocks per second, which is 170 to 280 times as many as before.

This speedup solves the bottleneck. The CVDs of the 1,622 instances that \tool verifies by super branching have 6.9 billion blocks.
Even at their highest rate, the four generators of \fbone would take 136 hours to list them, whereas \tool completes
these proofs in 28 hours. With the old generator, \tool takes 4.6$\times$ as long on the fully connected networks and 5.1$\times$ on the CNNs (\cref{tab:parts}).

\paragraph{Super branching on the GPUs.}
GPUs are only efficient on large batches, so a worker does not bound a new node right away. It collects the nodes in pools, one for each node size, and bounds a pool as soon as it holds two full batches. The smallest nodes go first, so the search goes deep before it goes wide, and the pools stay small (\cref{fig:worker} in the appendix).
Unknown nodes are refined by indexing their focus sets with a stored covering.
In \tool, the whole tree stays on the GPUs instead of the CPU. Together with the
block generator, this makes the fully connected networks 5.2$\times$ and the CNNs 5.3$\times$ faster.

\paragraph{Work stealing and dropping repeats.}
Each of $w$ workers takes every $w$-th covering block. With \emph{work stealing}~\cite{blumofe1999stealing}, a worker that finishes early takes over half of the pending nodes of the busiest one. Small nodes are reached from many parents, so each worker also drops repeats with a hash table per node size (\cref{sec:app-search}).

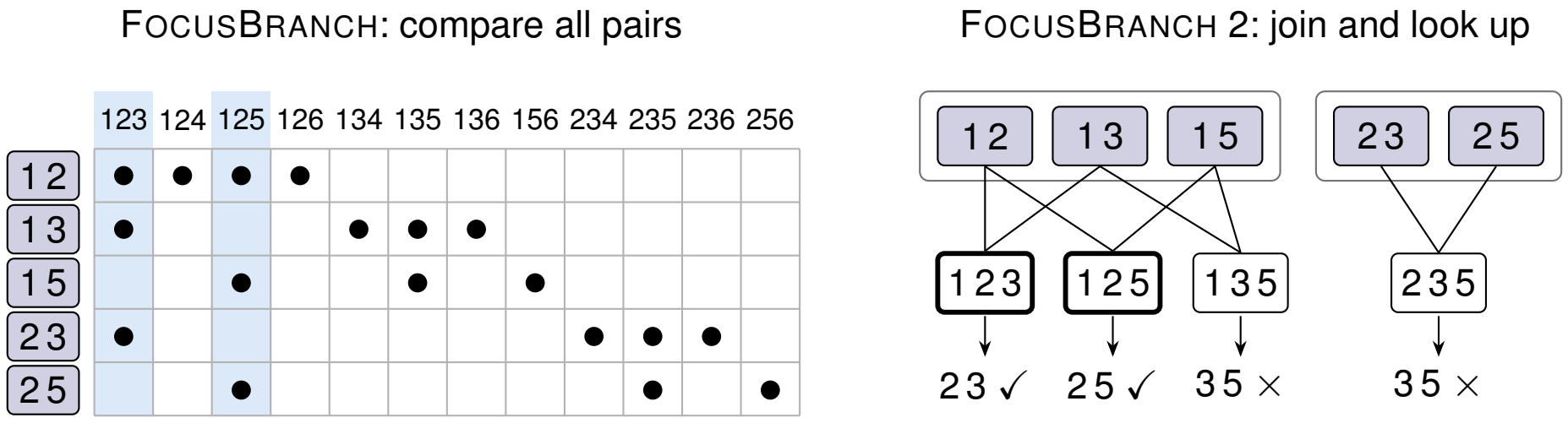
\begin{figure}[t]
\centering
\begin{tikzpicture}[fig, x=1mm, y=1mm,
  nd/.style={draw, rounded corners=1.5pt, minimum height=4.6mm, minimum width=7.4mm, inner sep=0pt, fill=white},
  unk/.style={nd, fill=figindigo!25}, keep/.style={nd, line width=1.1pt}, m/.style={font=\sffamily\scriptsize, inner sep=0pt}]
  \node at (31,0) {\fbone: compare all pairs};
  \foreach \x in {0,2} { \fill[figblue!16] (7+4.6*\x,-5) rectangle ++(4.6,-25.4); }
  \foreach \c [count=\i from 0] in {123,124,125,126,134,135,136,156,234,235,236,256} { \node[m] at (9.3+4.6*\i,-7.2) {\c}; }
  \foreach \u [count=\j from 0] in {1\,2,1\,3,1\,5,2\,3,2\,5} { \node[unk, minimum width=5.6mm, minimum height=3.8mm] at (3,-11.6-4.2*\j) {\u}; }
  \foreach \i in {0,...,12} { \draw[black!30] (7+4.6*\i,-9.5) -- (7+4.6*\i,-30.4); }
  \foreach \j in {0,...,5} { \draw[black!30] (7,-9.5-4.18*\j) -- (62.2,-9.5-4.18*\j); }
  \foreach \i/\j in {0/0,1/0,2/0,3/0, 0/1,4/1,5/1,6/1, 2/2,5/2,7/2, 0/3,8/3,9/3,10/3, 2/4,9/4,11/4} { \fill (9.3+4.6*\i,-11.6-4.2*\j) circle[radius=0.75]; }
  \begin{scope}[xshift=73mm]
    \node at (24,0) {\tool: join and look up};
    \foreach \x/\u/\n in {0/{1\,2}/a,9/{1\,3}/b,18/{1\,5}/c,31/{2\,3}/d,40/{2\,5}/e} { \node[unk] (\n) at (3.7+\x,-8.5) {\u}; }
    \draw[black!55, rounded corners=2pt] (-1.4,-5) rectangle (26.8,-12); \draw[black!55, rounded corners=2pt] (29.6,-5) rectangle (48.8,-12);
    \node[keep] (p) at (3.7,-20) {1\,2\,3}; \node[keep] (q) at (13.7,-20) {1\,2\,5}; \node[nd] (r) at (23.7,-20) {1\,3\,5}; \node[nd] (s) at (39.2,-20) {2\,3\,5};
    \foreach \u/\v in {a/p,b/p,a/q,c/q,b/r,c/r,d/s,e/s} { \draw (\u.south) -- (\v.north); }
    \foreach \x/\t in {3.7/{2\,3 \checkmark},13.7/{2\,5 \checkmark},23.7/{3\,5 $\times$},39.2/{3\,5 $\times$}} { \node (l\x) at (\x,-28) {\t}; \draw[->] (\x,-22.6) -- (\x,-25.8); }
  \end{scope}
\end{tikzpicture}
\caption{From level 2 to level 3 on a toy image with six pixels and the unknown pairs 12, 13, 15, 23 and~25. Left: \fbone creates twelve children and compares each one with
all unknown nodes. A dot marks a parent, and the children with three unknown parents are kept. Right: \tool joins only
unknown nodes with the same first pixel, and looks up the last parent, which takes four look-ups instead of 60 comparisons.}
\label{fig:join}
\end{figure}

\paragraph{Concrete branching.}
A concrete node of level $l+1$ only has to be bounded if all its $l+1$ parent concrete nodes of level $l$ are unknown (\cref{sec:background}).
To find these nodes, the search has to compare the unknown nodes of a whole level with each other. There can be millions of them, so this step needs an efficient algorithm.
Let $n$ be the number of unknown nodes of
level~$l$. \fbone extends each of them by every pixel after the last pixel of its focus set, which creates every child exactly once, and compares each child with all
$n$ nodes (\cref{fig:join}, left).
This takes $O(n^2V)$ comparisons.

\begin{figure}[t]
\noindent\begin{minipage}[c]{0.6\textwidth}
\footnotesize
\hrule height 0.6pt
\begin{tabbing}
\hspace*{4.5mm}\=\hspace*{4mm}\=\hspace*{4mm}\=\kill
1 \> $U\gets$ the unknown nodes of level $l$\\
2 \> \textbf{while} $U\neq\emptyset$ and $l<\epsilon$ \textbf{do}\\
3 \>\> sort $U$, and group it by the first $l-1$ pixels\\
4 \>\> \textbf{for each} pair $u,v$ of a group \textbf{do}\\
5 \>\>\> $c\gets u\cup v$, a node with $l+1$ pixels\\
6 \>\>\> keep $c$ if its other $l-1$ parents are in $U$\\
7 \>\> bound the kept nodes at level $l+1$\\
8 \>\> $U\gets$ the unknown ones; $l\gets l+1$\\
9 \> try $U$ by input splitting, the rest by MILP
\end{tabbing}
\vspace*{-\baselineskip}
\hrule height 0.6pt
\end{minipage}\hfill\begin{minipage}[c]{0.38\textwidth}
\includegraphics[width=\linewidth]{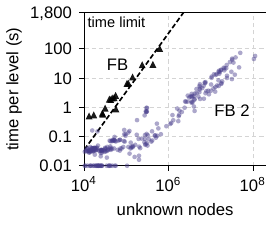}
\end{minipage}
\caption{Concrete branching in \tool. Left: the procedure. Line~1 bounds all nodes of the level or takes over what super branching left unknown. Right: time of lines 3--6 on four H100 GPUs for \fbone (FB) and \tool (FB\,2), on
levels with at least 10,000 unknown nodes. Times under 0.01\,s are drawn at 0.01\,s. Dashed: \fbone's cost model.}
\label{fig:concrete}
\end{figure}

\tool never creates most of these children. If a child has to be kept, its parents without the last and without the second last pixel are both unknown, and they
share their first $l-1$ pixels. It is therefore enough to join the unknown nodes with the same first $l-1$ pixels, as the Apriori algorithm does for frequent itemsets~\cite{agrawal1994apriori}, and to look
up the other $l-1$ parents of each result (\cref{fig:join}, right). \Cref{fig:concrete} shows the whole procedure. Sorting puts the nodes of a group next to each other, a
node has fewer than $V$ partners, and a look-up is a binary search among the sorted hashes of the unknown nodes.
Two different nodes can have the same hash, so a look-up may take a proven parent for an unknown one. In this rare case, a child is bounded without need, but a child that has to be bounded is never dropped.
The join takes $O(nVl\log n)$ time, which is almost linear in $n$ instead of quadratic.

All of this runs on the GPUs, and each GPU joins an equal share of the pairs of unknown nodes.
On afc2~\#67 at $\epsilon=6$, \fbone takes 30\,s to build a level from 420,000 unknown nodes, whereas
\tool takes 0.07\,s from 404,000. It has slightly fewer unknown nodes at this level because its bounds are tighter (\cref{sec:bounds}).
The largest level of our benchmark has 4.7 billion nodes, which \tool builds from 49 million unknown ones in 73\,s. 
Over all instances that it verifies, \tool builds its levels in 504\,s, while the cost model of \fbone predicts 1,700 hours for the same levels.

\section{Engineering the Node Bounds}\label{sec:bounds}

\begin{figure}[t]
\centering
\includegraphics{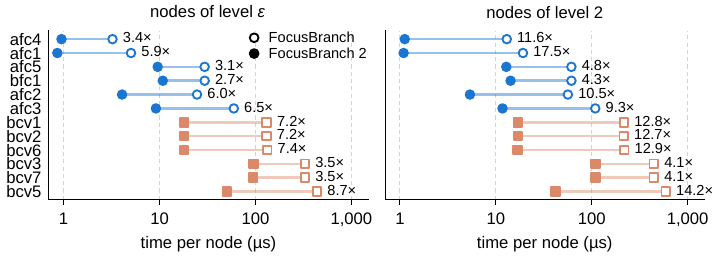}
\caption{Time to bound a node with 40 pixels on one H100 GPU, and speedups, with the batch sizes that each tool uses in real runs
(400--800 nodes for \fbone, 512--4,096 for \tool). Each point is
a mean over random nodes of three images at $\epsilon=5$ (bcv5: one image, $\epsilon=3$). The large bcv4 is left out. The upper six
networks are fully connected, the lower six are CNNs, and each group is sorted by size.}
\label{fig:nodes}
\end{figure}

Now that the GPUs no longer wait for covering blocks, they spend almost all of the search on bounding nodes. This section makes the back-substitution and the concretization of \cref{sec:background} cheaper, and some of the bounds tighter. A node bound becomes 3--9$\times$ faster at level~$\epsilon$ and 4--18$\times$ at level~2 (\cref{fig:nodes}).

The coefficients of one affine bound of a pre-activation neuron form a \emph{row}, and the rows of a layer form a tensor of shape (node batch size $\times$ current layer neurons $\times$ previous layer neurons). A ReLU scales the tensor's entries, and an affine layer multiplies the tensor by its weights, so the last dimension moves back layer by layer to the input, where each row of $VC$ columns is concretized.

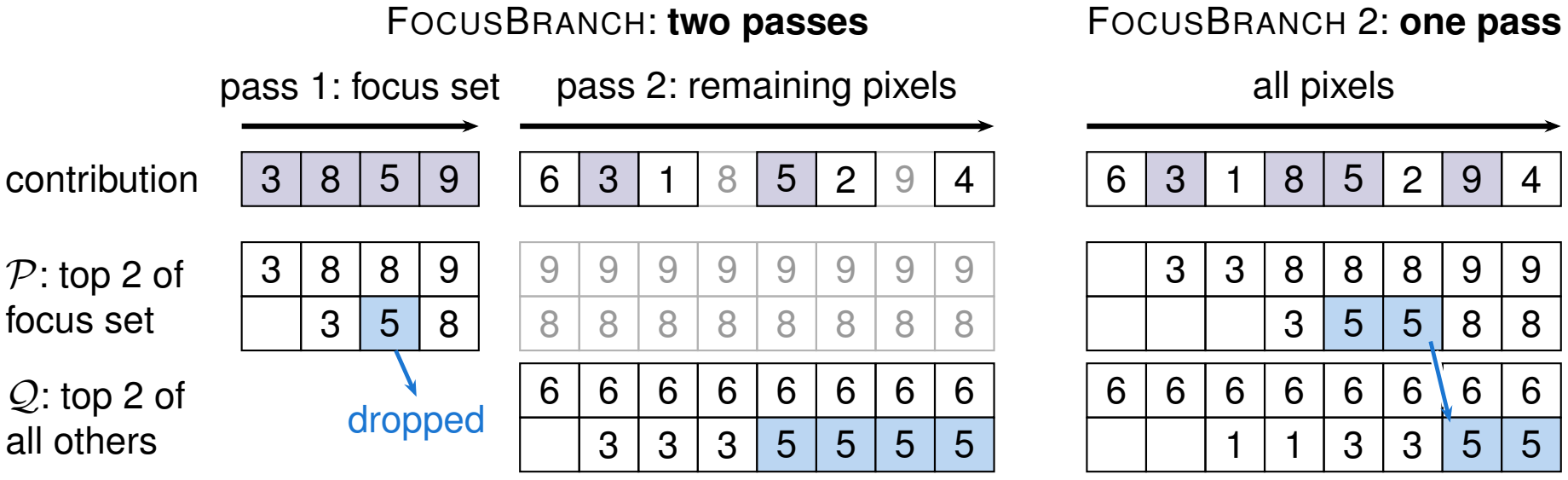
\begin{figure}[t]
\centering
\begin{tikzpicture}[fig, x=4.6mm, y=1mm,
  c/.style={draw, minimum width=4.6mm, minimum height=4.2mm, inner sep=0pt}, s/.style={c, fill=figindigo!25}, b/.style={c, fill=figblue!30},
  g/.style={c, draw=black!30, text=black!40}, t/.style={anchor=west, inner sep=0pt, align=left}, pass/.style={->, line width=1.2pt},
  five/.style={->, line width=0.9pt, figblue}]
  \node[t] at (0,-12) {contribution}; \node[t] at (0,-21.1) {$\gP$: top 2 of\\[-1pt] focus set}; \node[t] at (0,-30.5) {$\gQ$: top 2 of\\[-1pt] all others};
  \begin{scope}[xshift=18.4mm]
    \node at (6.5,0) {\fbone: \textbf{two passes}};
    \node at (2,-5) {pass 1: focus set}; \draw[pass] (0,-7.9) -- (4,-7.9);
    \foreach \i/\v/\p/\q/\k in {0/3/3//c,1/8/8/3/c,2/5/8/5/b,3/9/9/8/c}
      { \node[s] at (\i+0.5,-12) {\v}; \node[c] at (\i+0.5,-19) {\p}; \node[\k] at (\i+0.5,-23.2) {\q}; }
    \draw[five] (2.6,-25.3) -- (2.95,-28.9); \node[figblue] at (2.95,-30.9) {dropped};
  \end{scope}
  \begin{scope}[xshift=40mm]
    \node at (4,-5) {pass 2: remaining pixels}; \draw[pass] (0,-7.9) -- (8,-7.9);
    \foreach \i/\v in {3/8,6/9} { \node[g] at (\i+0.5,-12) {\v}; } %
    \foreach \i/\v/\k in {0/6/c,1/3/s,2/1/c,4/5/s,5/2/c,7/4/c} { \node[\k] at (\i+0.5,-12) {\v}; }
    \foreach \i/\q/\h in {0//c,1/3/c,2/3/c,3/3/c,4/5/b,5/5/b,6/5/b,7/5/b}
      { \node[g] at (\i+0.5,-19) {9}; \node[g] at (\i+0.5,-23.2) {8}; \node[c] at (\i+0.5,-28.4) {6}; \node[\h] at (\i+0.5,-32.6) {\q}; }
  \end{scope}
  \begin{scope}[xshift=84mm]
    \node at (4,0) {\tool: \textbf{one pass}};
    \node at (4,-5) {all pixels}; \draw[pass] (0,-7.9) -- (8,-7.9);
    \foreach \i/\v/\k/\p/\q/\h/\x/\y/\z in {0/6/c///c/6//c,1/3/s/3//c/6//c,2/1/c/3//c/6/1/c,3/8/s/8/3/c/6/1/c,4/5/s/8/5/b/6/3/c,5/2/c/8/5/b/6/3/c,6/9/s/9/8/c/6/5/b,7/4/c/9/8/c/6/5/b}
      { \node[\k] at (\i+0.5,-12) {\v}; \node[c] at (\i+0.5,-19) {\p}; \node[\h] at (\i+0.5,-23.2) {\q}; \node[c] at (\i+0.5,-28.4) {\x}; \node[\z] at (\i+0.5,-32.6) {\y}; }
    \draw[white, line width=2.2pt] (5.85,-25.4) -- (6.08,-29.6); \draw[five] (5.8,-24.6) -- (6.13,-30.9);
  \end{scope}
\end{tikzpicture}
\caption{Concretizing one row for one node with $\epsilon=4$ and $l=2$, on a toy image with eight pixels. Each column is a step. It shows the contribution of one pixel and, under it, the list after this step. The focus set is shaded. By~\cref{eq:concretize}, $\gP$ gets its two largest contributions (9 and 8), and $\gQ$
the two largest of all others (6 and 5). \fbone drops the 5 (blue) when the 9 arrives, and has to read it again in the second pass, which skips the 8 and the 9.
In \tool, it moves on to $\gQ$ instead.}
\label{fig:concretize}
\end{figure}

\paragraph{Fused concretization.}
For every node, the affine bounds of all pre-activation neurons and margins have to be concretized. At level~2, this step takes \fbone 51--79\% of the time to bound a node on the fully connected networks, and 29--43\% on the CNNs.
At level~$\epsilon$, a node only changes pixels of its focus set, so only the contributions of these pixels are needed. There, the step takes 12--33\% of the time on the fully connected networks, and 4--10\% on the CNNs.
\Cref{fig:concretize} shows the step before and after. As an example, take 400 nodes, 256 neurons and 784 pixels, i.e., a $400\times256\times784$ tensor of 32-bit floats.

\fbone computes the contributions $\Delta_i$ with four PyTorch operations on the whole tensor. It multiplies the coefficients by $h^+$ and by $h^-$, compares them with zero, and selects the product that fits the sign. Each operation writes a result of the same shape to the GPU's memory.
Afterwards, a CUDA kernel needs two passes over the contributions. The first goes through the focus set to find $\gP$, and the second through the remaining pixels to find $\gQ$. Together with the product $w^\top\nomvx$, this moves 42 bytes per 4-byte coefficient, i.e., 3.4\,GB in the example, in 2.1\,ms on an H100.

In \tool, one kernel reads each row only once, and writes only the bounds. Each row is handled by a warp of 32 GPU threads.
Each thread computes the contributions of its share of the pixels one by one, and inserts them into a sorted list of $\epsilon$ slots that stays in registers. A pixel of the focus set, which is marked in a bit mask, may enter the list at any slot, and any other pixel only after the first $l$ slots. If a pixel of the focus set is pushed out of the first $l$ slots, it moves on into the others and competes with the remaining pixels.
One pass is therefore enough, because the first $l$ slots always hold $\gP$ and the others hold $\gQ$ for the pixels read so far.
At the end, the warp merges its 32 lists into one by reduction.
This moves 4 bytes per coefficient, i.e., 0.3\,GB in the example, in 0.46\,ms. It also saves 1\,GB of intermediate results, which enables larger batches.

\paragraph{Fused back-substitution.}
The same idea helps in the step through a ReLU layer, where the positive coefficients of a row are multiplied by one slope and the negative ones by another. \fbone splits the tensor into its positive and negative part, once for the constants and once for the coefficients, scales the parts and adds them up. This writes seven tensors of the same shape. In \tool, one kernel reads each coefficient once and writes the result. 
In the setting of \cref{fig:nodes}, the two kernels alone make a node bound 1.1--3.5$\times$ faster than in \fbone at level~$\epsilon$, and 2.2--4.1$\times$ at level~2.

\paragraph{Sparse back-substitution through convolutions.}
A neuron of a convolution depends only on a receptive field of the previous layer, so most coefficients of its row are zero. Dense back-substitution multiplies these zeros as well. \tool back-substitutes such rows over their receptive fields only, through the ReLU relaxation and the convolution in one pass. This is a standard technique in $\ell_\infty$ verifiers~\cite{boopathy2019cnncert,muller2021gpupoly}. Here, it is combined with the $\ell_0$ concretization, which then reads only the non-zero columns. The bounds do not change. On top of the two fused kernels above, this makes the CNNs 2.5$\times$ faster (\cref{tab:parts}).

\paragraph{Pruning stable neurons.}
A neuron that is \emph{stable} on the whole ball $\eball$, i.e., always active or always inactive, is so in every node. \tool therefore bounds the ball once, removes the always-inactive neurons together with their weights,
keeps the always-active ones as identities and bounds only the remaining \emph{unstable} neurons per node. The same reduction is known for other specifications~\cite{zhong2023reduction}. On afc1~\#74 at $\epsilon=4$, this leaves 116 of 512 hidden neurons. The pruning makes the fully connected networks 1.6$\times$ faster (\cref{tab:parts}).  

\paragraph{Interval bounds.}
Back-substitution does not always give the tighter bounds. On networks that are trained with interval bounds, plain interval
arithmetic can beat CROWN~\cite{lyu2021towards}, because of the slopes that CROWN and DeepPoly choose for the lower relaxation
of a ReLU. We see this effect from the third layer on in afc1--afc5, which are adversarially trained in the $\ell_0$ setting with the certified defense of auto\_LiRPA~\cite{autolirpadefense,autolirpascript}. By default, its loss is partly computed with interval bounds~\cite{zhang2020crownibp}.
On fully connected networks, \tool therefore computes both bounds for the pre-activation neurons and the margins, and keeps the tighter ones, as GPUPoly~\cite{muller2021gpupoly} does. The intervals cost at most 3\% of a bound's time, and make these networks 2.1$\times$ faster (\cref{tab:parts}).

The effect grows with the depth (\cref{sec:app-search}), and is small on afc1 and afc4, which have only two hidden layers. On CNNs, almost every neuron is unstable on the ball, and the intervals never made one stable, so both are skipped.

\paragraph{Nodes of level $\epsilon$.}
At level $l=\epsilon$, the set $\gQ$ in \cref{eq:concretize} is empty, so a bound only needs $w^\top\nomvx+b$ and the columns of the focus set.
The back-substitution ends with a product $A\,W_1$, where the tensor~$A$ has one column per neuron of the first layer, and $W_1$ holds the weights of this layer.
\fbone computes this full product and then selects the columns of the focus set. On fully connected networks, \tool computes only the columns $A\,W_1[:,\gS]$, and $w^\top\nomvx$ as $A\,(W_1\nomvx)$, which makes the bounds about 1.3$\times$ faster.

\paragraph{Input splitting before MILP.}
The hard nodes that remain are unknown concrete nodes of level $\epsilon$. Such a node is a box in input space, in which only $\epsilon$ pixels vary. Verifiers for low-dimensional inputs
split such boxes and bound the pieces~\cite{wang2018reluval}, and Bunel et al.~\cite{bunel2024compressed} do the same at the end of
a search over sparse signals. Before calling MILP, \tool halves the box of an unknown node along these pixels, at most three times per pixel and color channel, and bounds at most 256 boxes. If this fails, the node goes to MILP.
On the 54 instances of \cref{tab:parts}, 43,216 nodes go to MILP without input splitting, and none with it. Almost all of them belong to the fully connected networks. Without input splitting, these take over 14$\times$ as long in total, mainly because of five instances (\cref{sec:eval}).

\section{Evaluation}\label{sec:eval}

We answer three research questions. (RQ1) How much faster is \tool than existing verifiers, and how many more instances does it verify? (RQ2) Where does the speedup come from? (RQ3) How reliable is the planner?

\begin{table}[t]
\caption{Comparison of \fbone (FB) and \tool (FB\,2) on the benchmark of \fbone.
The rows group the instances by the type of their network (FC: fully connected) and by the time that FB took for each of them. Time~(s) is the total running time on the instances that both tools verify.}
\label{tab:bench}
\centering
\setlength{\tabcolsep}{3pt}
\renewcommand{\arraystretch}{1.08}
\begin{tabular}{llN{14mm}N{9.5mm}N{9.5mm}N{14mm}N{12mm}N{12.5mm}}
\toprule
& & & \multicolumn{2}{c}{\#Verified} & \multicolumn{2}{c}{Time (s)} & \\
\cmidrule(lr){4-5}\cmidrule(lr){6-7}
Networks & Time of FB & \multicolumn{1}{c}{\#Instances} & \multicolumn{1}{c}{FB} & \multicolumn{1}{c}{FB\,2} & \multicolumn{1}{c}{FB} & \multicolumn{1}{c}{FB\,2} & \multicolumn{1}{c}{Speedup}\\
\midrule
\multirow{6}{*}{FC} & $<$5\,s & 1,090 & 1,090 & 1,090 & 421 & 62 & 6.8$\times$\\
 & 5--20\,s & 265 & 265 & 265 & 2,912 & 271 & 10.7$\times$\\
 & 20--100\,s & 117 & 117 & 117 & 5,035 & 362 & 13.9$\times$\\
 & 100--1,800\,s & 127 & 127 & 127 & 63,040 & 3,776 & 16.7$\times$\\
  & unresolved & 197 & 0 & 119  & --- & --- & ---\\
 \cmidrule{2-8} & all & 1,796 & 1,599 & 1,718 & 71,407 & 4,470 & 16.0$\times$\\
\midrule
\multirow{5}{*}{CNN} & $<$20\,s & 708 & 708 & 708 & 8,022 & 1,033 & 7.8$\times$\\
 & 20--100\,s & 281 & 281 & 281 & 11,470 & 1,783 & 6.4$\times$\\
 & 100--1,800\,s & 203 & 203 & 203 & 92,366 & 15,015 & 6.2$\times$\\
  & unresolved & 163 & 0 & 99  & --- & --- & ---\\
 \cmidrule{2-8} & all & 1,355 & 1,192 & 1,291 & 111,858 & 17,831 & 6.3$\times$\\
\midrule
all &  & 3,151 & 2,791 & 3,009 & 183,264 & 22,302 & 8.2$\times$\\
\bottomrule
\end{tabular}
\end{table}

\paragraph{Setup.}
The benchmark of \fbone includes 13 networks: six are fully connected networks for MNIST with two to six hidden layers and 384 to 1,536 neurons (afc1--afc5, bfc1), and seven are CNNs for MNIST (bcv1--bcv4),
CIFAR-10 (bcv5) and Fashion-MNIST (bcv6, bcv7). Six CNNs have 3,604 to 4,852 neurons, and bcv4 has 34,688. The benchmark uses the first 100 test images\footnote{For Fashion-MNIST, these are the first 100 images of the test file that \coverd~\cite{coverd} uses ({\useOriginalUrlSetting\url{https://www.kaggle.com/datasets/zalando-research/fashionmnist}}), which is not the official test set.} at budgets $\epsilon=3$ to~6 for eleven networks, and the first ten at $\epsilon=3$ for bcv4 and bcv5. An \emph{instance} is one of these images with a network and a budget.

As in the evaluation of \fbone~\cite{deng2026focusbranch}, we use four NVIDIA H100 GPUs and a time limit of 30 minutes per instance. Only bcv4 has a time limit of one hour, so we report it separately. We also skip the same instances as that evaluation, namely those whose image the network misclassifies, and those for which an attack or a run at a smaller budget had already found a counterexample. Without bcv4, this leaves 3,229 instances.

We ran \tool once on every instance, with five MILP workers (on bcv5, \fbone had 50). For \fbone, we take the times recorded in its evaluation. They come from another cluster with the same GPUs but other CPUs (AMD EPYC 9454, ours are Intel Xeon Platinum 8570). As a check, we repeated 74 random runs of the published version on our nodes. The verdicts agree on 73 of them, whose total times differ by at most 6\% (\cref{sec:app-eval}).

\begin{figure}[t]
\centering
\includegraphics{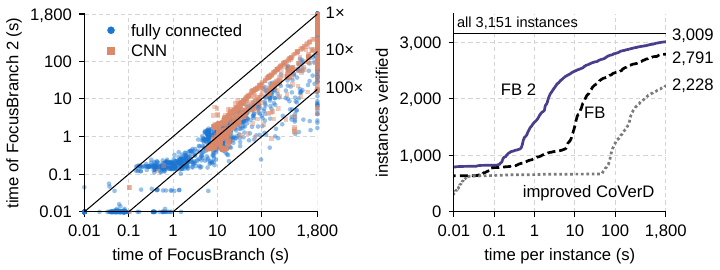}
\caption{Results on the 3,151 instances of \cref{tab:bench}. Left: running time of the two tools on each instance, where unresolved instances are
drawn at 1,800\,s, and times under 0.01\,s at 0.01\,s. The diagonal lines mark speedups of 1$\times$, 10$\times$ and 100$\times$. Right: number of
instances that FB, FB\,2 and the improved \coverd verify within a given time.}
\label{fig:scatter}
\end{figure}

\paragraph{RQ1: Comparison with \fbone.}
\tool \emph{refutes} 78 of the 3,229 instances with counterexamples, and \fbone only 49. How long a refutation takes depends on when the search happens to reach a counterexample, so we compare the tools on the other 3,151 instances (\cref{tab:bench,fig:scatter}). \tool verifies 3,009 of them, and \fbone only 2,791.\footnote{The paper of \fbone
reports 2,799 of 3,189 instances (88\%), because it counts bcv4 (eight of nine) and leaves out only the 49 instances that \fbone refutes. Counted in this way, \tool verifies 3,017 (95\%).}
\tool verifies all of these 2,791 instances as well, and it uses significantly less time. \fbone took 50.9 hours for them, while \tool took only 6.2 hours, which is 8.2$\times$ faster.
Of the 2,791 instances, 1,696 take \fbone at least 5\,s. Their median speedup is 10.3$\times$, and 80\% lie between 4.5$\times$ and 22.9$\times$. The largest is 850$\times$, on bfc1~\#84 at $\epsilon=4$ (1,263\,s to 1.5\,s). None of the other instances gets slower by more than 0.04\,s.

The gain is larger on the fully connected networks (16.0$\times$) than on the CNNs (6.3$\times$). It is 12--32$\times$ on each fully connected network and 9--13$\times$ on four CNNs, and still 4.4$\times$ on bcv3 and bcv7, whose fully connected hidden layer has more neurons (1,000 instead of 100). Within 90\,s per instance, \tool already verifies as many as \fbone within 30 minutes.
The whole benchmark, including the refuted instances and bcv4, took \fbone 424 GPU-hours and \tool only 205, most of them on instances that \fbone leaves unresolved.
On bcv4, both tools verify the same eight of nine instances, but \fbone needs 6,346\,s and \tool only 2,788\,s (2.3$\times$ faster).

\fbone leaves 360 of the 3,151 instances unresolved. It timed out on 90 of them, and gave up 211 because it expected the search to take too long. The other 59 were not run, because \fbone had failed on the same image at a smaller budget. In contrast, \tool verifies 218 of these 360 instances, in 437\,s on average. It gives up 115, all but two of them in about two seconds, and times out on the remaining 27.

Moreover, \tool refutes 29 instances that \fbone leaves unresolved, so it resolves 247 of 389 in total (63\%). We confirmed that all 78 refutations of \tool are valid by running the networks on the counterexamples.\footnote{In 41 cases, the image that Gurobi returns lies on the decision boundary up to rounding errors, but other values of the same pixels change the label.}

\paragraph{RQ1: Comparison with earlier verifiers.}
The evaluation of \fbone includes the two strongest earlier verifiers: \coverd~\cite{coverd} and an improved version with the tighter $\ell_0$ bounds of Shapira and Drachsler-Cohen~\cite{shapira2026tight}. At $\epsilon=5$, \tool verifies 711 of our
724 instances, while \coverd, the improved \coverd and \fbone verify 100, 375 and 641~\cite{deng2026focusbranch}, respectively.
Without bcv5, for which that evaluation only has results from other hardware, the improved \coverd verifies 2,228 of our instances in 127 hours. \tool verifies these in 51 minutes (151$\times$), and 776 more instances. 
A part of this gap comes from how the earlier verifiers handle rounding errors. \coverd computes its bounds with GPUPoly~\cite{muller2021gpupoly}, which accounts for these errors. According to the comments in the code of GPUPoly, this makes it two to three times slower. The improved \coverd adds its concretization over the $\ell_0$ ball to GPUPoly, and still accounts for rounding errors. \tool does not (\cref{sec:conclusion}).

\begin{table}[t]
\caption{Running time~(s) of each stage, in total over the instances that both tools verify. BaB stands for branching and bounding. Input splitting and
MILP count as super BaB when they run alongside it, and as concrete BaB otherwise.}
\label{tab:time}
\centering
\setlength{\tabcolsep}{4.2pt}
\renewcommand{\arraystretch}{1.1}
\begin{tabular}{llN{13mm}N{15mm}N{19mm}N{12mm}}
\toprule
Networks & Tool & \multicolumn{1}{c}{Planning} & \multicolumn{1}{c}{Super BaB} & \multicolumn{1}{c}{Concrete BaB} & \multicolumn{1}{c}{Total}\\
\midrule
FC (1,599) & \fbone & 3,496 & 52,739 & 15,172 & 71,407\\
 & \tool & 336 & 3,671 & 463 & 4,470\\
\midrule
CNN (1,192) & \fbone & 8,599 & 102,608 & 650 & 111,858\\
 & \tool & 1,309 & 16,388 & 135 & 17,831\\
\bottomrule
\end{tabular}
\end{table}

\paragraph{RQ2: Speedup analysis.}
\Cref{tab:time} splits the running time into planning, super branching and bounding (super BaB), and concrete branching and bounding (concrete BaB). Super BaB takes
most of the time in both tools. Compared with \fbone, \tool is 7.4$\times$ faster in planning (\cref{sec:app-search}), 7.7$\times$ in super BaB, and 26$\times$ in concrete BaB.

Super BaB is faster for two reasons. First, bounding nodes takes 5.8$\times$ less GPU time. Second, the GPUs wait less for covering blocks. Summed over all runs, the GPUs of \fbone bound nodes during only 72\% of the super BaB time, and those of \tool during 96\%. In a typical run, the difference is much larger, with medians of 29\% and 80\%.\footnote{The medians are over the 1,504 instances where super BaB takes \fbone at least a second. \tool uses super BaB on 1,389 of them.}

MILP is another bottleneck of \fbone. On the 2,791 instances that both tools verify, \fbone sends 98,805 nodes to MILP, and the 206 instances with such nodes take 28\% of its time. In contrast, \tool sends only four nodes, and is 17$\times$ faster on these instances. In all of its 3,009 proofs, \tool sends only six. MILP now mainly finds the counterexamples.

\begin{table}[t]
\caption{What the main parts of \tool contribute: slowdown of the total time without each of them. A dash marks parts that do not apply, and ``$>$'' a total with runs that time out.}
\label{tab:parts}
\centering
\setlength{\tabcolsep}{6pt}
\renewcommand{\arraystretch}{1.08}
\begin{tabular}{lN{22mm}N{22mm}}
\toprule
Without this part & \multicolumn{1}{c}{FC} & \multicolumn{1}{c}{CNN}\\
\midrule
super branching on the GPUs & 5.15$\times$ & 5.34$\times$\\
\quad only the block generator & 4.63$\times$ & 5.12$\times$\\
\midrule
fused concretization & 1.80$\times$ & 1.00$\times$\\
fused back-substitution & 1.56$\times$ & 1.81$\times$\\
sparse back-substitution & --- & 2.52$\times$\\
pruning of stable neurons & 1.58$\times$ & ---\\
interval bounds & 2.14$\times$ & ---\\
focus-set columns at level $\epsilon$ & 1.15$\times$ & ---\\
large batches & 1.31$\times$ & 1.17$\times$\\
\midrule
input splitting & $>$14$\times$ & 1.01$\times$\\
\bottomrule
\end{tabular}
\end{table}

\Cref{tab:parts} shows how much slower \tool gets if one of its main parts is turned off or replaced by that of \fbone. We measure this on 54 instances at $\epsilon=4$ and~5, each of which takes \fbone about 15\,s or more. We drew 46 of them at random from ten pairs of network and budget, and used the other eight during development. All runs use four H100 GPUs, except those for the two fused kernels, which use one GPU and 51 of the instances. Without large batches, every batch has 200 nodes. Two complete runs differ by at most 2.4\%.

Super branching on the GPUs contributes most across both kinds of networks. Without it, the fully connected networks take 5.2$\times$ and the CNNs 5.3$\times$ as long, mostly because of the block generator. The old generator does not get faster with more GPUs (\cref{sec:search}). On the 35 shortest instances, it slows \tool down by about 3$\times$ with one GPU, but by 5--7$\times$ with four. Both rows are measured without work stealing and the check for repeated nodes (\cref{sec:app-eval}). The slowdowns do not multiply, because the parts interact.

Among the parts of the node bounds, sparse back-substitution matters most for the CNNs, and interval bounds for the fully connected networks. Without the fused concretization, searches that start at a level less than $\epsilon$ take 2.6$\times$ as long, and those at level~$\epsilon$, which read only the focus-set columns, 1.2$\times$. The CNNs do not need it, as most of their rows are sparse and have their own kernels.

Input splitting matters most for the fully connected networks, but mainly on five of their 26 instances. Without it, these take 4 to over 700 times as long, as up to 35,000 nodes go to MILP. The geometric mean of all 26 slowdowns is 2.3$\times$.

Some parts change these totals by at most 12\% each and are therefore not in the table, namely the planner's sampling rule (\cref{sec:app-search}), work stealing, the check for repeated nodes, and the join. The join pays off when the levels are large. On 27 of the 218 instances that only \tool verifies, the cost model of \fbone predicts a timeout just for building the levels.

\paragraph{RQ3: Reliability of the planner.}
The planner gives up an instance if its lowest estimate is more than 1.3 times the time limit, or twice the limit for plans that start at a level less than $\epsilon$. We compare the estimates with the actual \emph{search time}, i.e., the running time without the planning, on the verified instances where one of the two is at least 5\,s (\cref{fig:plan} in the appendix). For \tool, these are 604 instances. The estimate is right within a factor of 1.5 for 83\% of them, and within a factor of~2 for 92\%. For \fbone, these are 80\% and 90\% of 987 instances. Five searches of \tool take more than ten times as long as estimated, but none takes less than half of its estimate. An estimate of more than twice the time limit is therefore a good reason to give up. These numbers leave out the 27 timeouts, six of which the planner expected to take less than 1,200\,s. In summary, we can trust the estimates to choose a plan and to give up early, but a low estimate does not rule out a timeout.

\section{Related Work}\label{sec:related}

\paragraph{Few-pixel robustness.}
Sparse attacks search for the changes that we rule out~\cite{papernot2016limitations,su2019onepixel,croce2019sparse,cina2025sigmazero}.
Randomized smoothing and ablation certify that no such change
exists~\cite{lee2019tight,levine2020ablation,jia2022almost}, also for patches~\cite{levine2020derandomized}, and so do ensembles over
disjoint parts of the input~\cite{hammoudeh2024provable}. 
These certificates scale to large networks, but they do not hold for a given network itself. They hold for a new classifier that takes a majority vote, either over many modified copies of the input, or over several networks that each see only a part of it.

Verifiers prove the robustness of the given network itself. \calzone~\cite{calzone} introduced covering designs for this task, and \coverd~\cite{coverd} built them from finite geometries.
Chiang et al.~\cite{chiang2020patches} and auto\_LiRPA~\cite{lirpa} bound an affine function over the whole $\ell_0$ ball by the largest contributions of the pixels. Shapira and Drachsler-Cohen~\cite{shapira2026tight} use it to improve \coverd.
\fbone~\cite{deng2026focusbranch} extends the bound and the search to nodes of all levels, and adds concrete branching and a planner.

\paragraph{Neural network verification.}
Complete verifiers for ReLU networks build on SMT solving~\cite{katz2017reluplex,wu2024marabou},
MILP~\cite{tjeng2019mip}, path enumeration~\cite{bak2020nnenum}, or branch-and-bound~\cite{bunel2020bab} over the
signs of neurons~\cite{wang2018neurify,wang2021beta} or over the input~\cite{wang2018reluval}. Their bounds
come from linear
relaxations~\cite{ehlers2017formal,wong2018provable,crown,deeppoly,lirpa}, which can be
tightened by optimizing their slopes~\cite{alphacrown} or by constraints over several
neurons~\cite{muller2022prima,zhang2022gcp}. Li et al.~\cite{li2023sok} survey the field, and the
yearly competition~\cite{brix2023vnncomp} compares the tools. 
Few of these tools support $\ell_0$ specifications, because the $\ell_0$ ball is not convex. auto\_LiRPA does, but bounding the whole ball at once is too loose for larger budgets~\cite{deng2026focusbranch}, and an exact MILP encoding of the ball does not scale~\cite[App.~H.4]{deng2026focusbranch}.

\paragraph{Fast bounds.}
GPUPoly~\cite{muller2021gpupoly} and CNN-Cert~\cite{boopathy2019cnncert} back-substitute convolutions over receptive fields, as
\tool does, and \abcrown~\cite{alphacrown,wang2021beta} runs bound propagation and branch-and-bound on GPUs for $\ell_\infty$ and general linear specifications.
For the concretization, Shapira and Drachsler-Cohen~\cite{shapira2026tight} extended a kernel of GPUPoly so that it selects the largest contributions over all pixels. The kernel of \tool also splits them by focus set, in the same pass and for a whole batch of nodes.  Interval bounds are common in the training of verifiable networks~\cite{gowal2019ibp,zhang2020crownibp,chiang2020patches}.
GPUPoly also computes them, and keeps the tighter of the interval bound and the back-substituted bound of every neuron, as \tool does. \calzone and \coverd build on GPUPoly.

\section{Conclusion and Discussion}\label{sec:conclusion}

\tool keeps the search of \fbone and verifies the same benchmark instances in 6.2 hours instead of 50.9 (8.2$\times$ faster). Within 90\,s per instance, it already verifies as many as \fbone within 30 minutes. The verifiers before \fbone had time limits of up to five hours~\cite{calzone,coverd,shapira2026tight}.

\paragraph{Limitations.}
\tool supports fully connected and convolutional ReLU networks. Other activations or residual connections need new
relaxations in the bounds layer. Super branching ends at level six, like the coverings of \coverd, so larger budgets are only in reach for easy images. At $\epsilon=6$, \tool leaves 129 of 634 instances unresolved, against 13 of 2,517 at smaller budgets.

Like most GPU
verifiers, \tool computes its bounds in floating point without directed rounding, so a verdict is sound only up to rounding errors,
which can matter in adversarial settings~\cite{jia2021floating,zombori2021fooling}. As in \fbone, most matrix products use TF32, a faster GPU format with only 10-bit mantissas, which makes these errors larger. Only MILP finds counterexamples, and it needs a commercial solver. Finally, the networks of the benchmark have at most 34,688 neurons, and only seven instances are color images.

\paragraph{Data availability.}
The source code of \tool and the networks are available at
\href{https://github.com/simpl-group/FocusBranch}{\texttt{github.com/\allowbreak simpl-group/\allowbreak FocusBranch}}. Our code is under the MIT license, and the parts by others, among them the networks, keep their original terms. The folder
\href{https://github.com/simpl-group/FocusBranch/tree/main/results}{\texttt{results}} there lists the verdict and the times of each tool for every instance of the benchmark. An
artifact with a container image, the scripts of the experiments and the records of all runs is in preparation.

\paragraph{Acknowledgments.}
This research was enabled in part by support provided by the Digital Research Alliance of Canada (\href{https://alliancecan.ca}{alliancecan.ca}).

\paragraph{Use of AI tools.}
We used Claude Code (Anthropic, with Claude Opus 5.5 and 5.6) to help with coding and debugging, overseeing experiments, and drafting and editing the paper.

\bibliographystyle{splncs04}
\bibliography{refs}

\clearpage
\appendix
\section*{Appendix}
\suppressfloats[t]

\section{Details of the Tool}\label{sec:app-tool}

\paragraph{Testing.}
The concretization kernels are compared with a direct PyTorch implementation of \cref{eq:concretize}, the join of unknown nodes with a brute-force version, and the sparse bounds with the dense ones. The covering blocks have to meet the definition of their design.
Such a comparison misses a mistake that both versions share, which is why we also sample images from random nodes. An error in the bookkeeping of the search does not lead to a wrong bound, but to a node that nobody ever
checks. We therefore test, for example, that the check for repeated nodes never drops a new one. The suite has over 270 tests and runs in a minute.

\paragraph{Deployment.}
The Python dependencies are pinned, the covering designs of the refinement come from \coverd, and one command compiles
the kernels. The times per node are measured within a few seconds, and kept in a SQLite database. With the batch sizes of our rule, a GPU worker and the verifier, which measures the node times, fit together into a GPU with 48\,GB.
If the memory runs out nevertheless, \tool halves the batch.

\paragraph{Options.}
Images with a known counterexample or a stored result are skipped. The option \texttt{-{}-demo} runs them anyway, and allows other settings than the benchmark's, e.g., two GPUs. The options \texttt{-{}-concrete-only} and \texttt{-{}-level-eps-only} reproduce the ablations of the \fbone paper, and \texttt{-{}-no-interval-meet} and \texttt{-{}-no-input-splitting} switch off parts of \tool. The option \texttt{-o} sets the start of the name of the JSON file with the records.

\paragraph{Extension.}
\Cref{tab:extend} shows which part of the code has to be changed for each kind of extension.

\begin{table}[!ht]
\caption{\tool extension.}
\label{tab:extend}
\centering
\small
\renewcommand{\arraystretch}{1.1}
\begin{tabular}{>{\raggedright\arraybackslash}p{0.19\textwidth}>{\raggedright\arraybackslash}p{0.75\textwidth}}
\toprule
to add & change\\
\midrule
a network & one entry in \texttt{models/\_\_init\_\_.py}: its weight file, layers and dataset. A script converts ONNX files and checks their layers.\\
a dataset & one entry in \texttt{data/\_\_init\_\_.py}: a CSV file with a label and the pixel values per image, their shape and normalization.\\
a node bound & the method \texttt{margin\_lbs}, which maps a batch of nodes to lower bounds on their margins.\\
a complete solver & one method of \texttt{MILPWorker}, which gets an image and a set of pixels, and returns a verdict and
a counterexample if there is one. This is how Gurobi is connected.\\
a covering & a text file with its blocks, and its size in a table. The planner uses the covering where it makes a plan
cheaper.\\
an activation & a subclass of \texttt{ActivationAT} with its relaxation and back-substitution, and its MILP constraints. The pruning, the interval bounds and the sparse kernels of \cref{sec:bounds} assume ReLU.\\
\bottomrule
\end{tabular}
\end{table}

\section{Details of the Search and the Node Bounds}\label{sec:app-search}

\paragraph{The loop of a worker.}
\Cref{fig:worker} shows the loop of a GPU worker during super branching. It always prefers the smallest nodes (line~2), so the search goes deep before it
goes wide, and the pools stay small. At the end, it bounds the last nodes of several sizes together (line~4), because a bounding call with few nodes spends most of its time on launch overhead.

\begin{figure}[!ht]
\centering
\begin{minipage}{0.97\textwidth}
\footnotesize
\hrule height 0.6pt
\begin{tabbing}
\hspace*{6mm}\=\hspace*{4mm}\=\hspace*{4mm}\=\kill
\phantom{0}1 \> \textbf{while} blocks or nodes are left, and the verifier has not stopped the search \textbf{do}\\
\phantom{0}2 \>\> \textbf{if} a pool is full \textbf{then} $B\gets$ two batches from the full pool of the smallest size\\
\phantom{0}3 \>\> \textbf{else if} blocks are left \textbf{then} add the next 4,096 to the pools by size; \textbf{continue}\\
\phantom{0}4 \>\> \textbf{else} $B\gets$ the pending nodes of the largest sizes, up to a full pool in total\\
\phantom{0}5 \>\> bound the nodes of $B$, and let $U_k$ be the unknown ones with $k$ pixels\\
\phantom{0}6 \>\> \textbf{for each} size $k$ \textbf{do}\\
\phantom{0}7 \>\>\> \textbf{if} $k>l$ \textbf{then} refine $U_k$, drop repeats, and add the children to the pools\\
\phantom{0}8 \>\>\> \textbf{else if} $l=\epsilon$ \textbf{then} try $U_k$ by input splitting (\cref{sec:bounds}), the rest by MILP\\
\phantom{0}9 \>\>\> \textbf{else} send $U_k$ to the verifier, which collects the unknown nodes of level~$l$
\end{tabbing}
\vspace*{-\baselineskip}
\hrule height 0.6pt
\end{minipage}
\caption{Super branching at level $l$ on a GPU worker, which starts with an equal share of the initial node's blocks. Nodes larger than every sample that the planner proved are refined without a bound, i.e., they skip line~5.}
\label{fig:worker}
\end{figure}

\paragraph{Dropping repeated nodes.}
Each worker keeps a hash table per node size, whose slots hold the last node that was hashed to them. A child is dropped only if its slot holds the same
pixels, so a collision can only let a repeat through. On bcv2~\#55 at $\epsilon=5$, i.e., on test image~55 with the CNN bcv2, this check cuts the time on one H100 GPU from 30\,s to 13\,s, but most instances have few repeats.

\paragraph{Planning.}
The planner derives all costs from the cached time per concrete node of each level (\cref{sec:architecture}), so a plan
does not depend on the load of the moment. At levels less than $\epsilon$, a super node takes as long as a concrete node, and at level $\epsilon$, the time grows linearly with the size of the focus set, because only the columns of its pixels are computed (\cref{sec:bounds}).
To save time, \tool samples super nodes only at levels where super branching could pay off, and it compares all refinement sizes and coverings with array operations instead of Python loops. The node times are measured on the full network, so the planner scales them by the fraction of the coefficients that the pruning of stable neurons leaves.

\paragraph{Batched calls.}
On a network with six layers, a bounding call takes at least 5\,ms, mostly because of launch overhead. On an easy image, it takes hardly longer for 2,000 nodes than for one. \fbone bounds the planner's samples and the last nodes of super branching one node size at a time, the samples in about 200 calls per level. \tool \emph{pads} the focus sets of several sizes to one width by repeating their last pixel, which counts once, and bounds them in one call.

\paragraph{Rows shared by a batch.}
Some rows are the same for all nodes of a batch, such as the rows of the first layer. For these, the contributions and their
global top-$\epsilon$ list are computed once, and each node scans only its focus set, in $O(|\gS|)$ instead of $O(V)$ time. Layers with shared rows are also back-substituted only once per batch.

\paragraph{Interval bounds.}
The tighter bounds of one layer help all later layers, so the effect grows with the depth. An example is afc2~\#97 at $\epsilon=6$. The pruning keeps only 88 unstable neurons in the last hidden layer with the intervals, instead of 243 without them. In random nodes with 40 pixels at level~5, only 31 of these 88 are still unstable on average, instead of 157 of the 243.
A node bound therefore takes about half the time, and fewer nodes stay unknown, which simplifies the search. With only two hidden layers, as in afc1 and afc4, the intervals can tighten only the margins.

\section{Details of the Evaluation}\label{sec:app-eval}

\paragraph{Time measurement.}
Running times are wall-clock times and include the planning. Each process first analyzes an extra image, so that one-time costs such as loading the kernels do not count.

\paragraph{Check runs of \fbone.}
Of the 73 repeated runs of \fbone with the same verdict, 55 had taken 5--100\,s and 18 had taken 100--1,800\,s. In total, the short runs take 2\% longer on our nodes, and the long ones 6\% less. We used the published version of \fbone, commit \texttt{4bde6ed}. The records of the evaluation come from the earlier version 0.9.0.

\paragraph{The main parts.}
The 54 instances of \cref{tab:parts} come from ten pairs of network and budget: afc1 and bfc1 at $\epsilon=4$, afc2, afc3 and afc5 at $\epsilon=5$, bcv1, bcv2, bcv3 and bcv6 at $\epsilon=5$, and bcv7 at $\epsilon=4$, plus one instance of afc5 at $\epsilon=4$. The two rows on super branching compare versions without work stealing and without the check for repeated nodes. The reason for the first is that the old generator computes the blocks one after the other, so an idle worker cannot take over a part of another worker's blocks. Together, work stealing and this check make the complete tool 1\% faster on the fully connected networks and 14\% faster on the CNNs. With the old generator, the planner also uses the cost estimate of \fbone for the blocks, and it chooses another plan for 10 of the 26 fully connected instances.

We measured the rows on super branching and on the fused kernels on a second machine with the same GPUs and AMD EPYC 9654 CPUs, always against the complete tool on the same machine. The rows on the fused kernels leave out three instances of afc3, because we could not measure them without other users on the GPU.

\begin{figure}[!ht]
\centering
\includegraphics{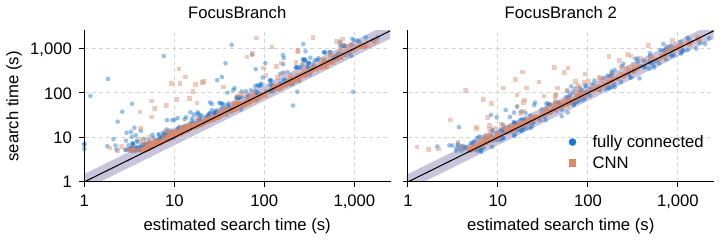}
\caption{Estimated and actual search time of the verified instances where at least one of the two is 5\,s or more: 987 for \fbone and 604 for \tool. In the shaded
area, the two differ by less than a factor of 1.5. Three estimates under 1\,s are drawn at 1\,s.}
\label{fig:plan}
\end{figure}

\paragraph{The planner's estimates.}
\Cref{fig:plan} shows the instances of RQ3. We leave out short searches, where both the estimate and the actual time are below 5\,s, and the 27 instances on which \tool times out. The planner expected six of these 27 to take less than 1,200\,s, and one only 75\,s. With \fbone, 18 instances take more than ten times as long as estimated.

Of the 115 instances that \tool gives up, 97 have an estimate of more than twice the time limit. \tool also stops if the next level of concrete nodes does not fit into the remaining time or the main memory.

When a search takes much longer than estimated, the image probably has a few decisive pixels. Nodes that contain all of these pixels stay unknown, but the few random nodes that the planner bounds rarely contain them all. The repeated nodes support this explanation, because unknown nodes that share many pixels have many children in common. In the 14 searches with super BaB that take more than four times as long as estimated, 10--39\% of the nodes are repeats. Where the estimate is within a factor of 1.5, this share is usually below 1\%.

\section{Anatomy of a Run}\label{sec:run}

\Cref{tab:run} follows afc5~\#27, an MNIST image on a fully connected network, through the stages of a run. About 70,000 node bounds are enough to rule out all
$2.4\times10^{12}$ sets of five pixels. The run also shows what the planner is good for. The worst of the three plans that it
compared was estimated to take over 300 times as long as the one that it chose. Finally, it shows how rare unknown nodes can be. All 20,000 random nodes of level~3 were proven, and yet the search found 54 unknown ones among the 80 million nodes of this
level.

\begin{table}[h]
\caption{One run of the benchmark, as the log of \tool reports it: afc5~\#27 at $\epsilon=5$ on four H100 GPUs, verified in 0.81\,s.}
\label{tab:run}
\centering
\small
\renewcommand{\arraystretch}{1.1}
\begin{tabular}{>{\raggedright\arraybackslash}p{0.17\textwidth}>{\raggedright\arraybackslash}p{0.685\textwidth}r}
\toprule
stage & what happens & time (s)\\
\midrule
planning & Of 20,000 random concrete nodes per level, 99.4\% are proven at level~2, and all at level~3. Estimates of the running time: 0.5\,s for super
branching from level~3, and 1.0\,s and 162\,s for concrete branching from levels~2 and~3. & 0.37\\
super BaB at level~3 & The initial node is covered by 16,276 blocks with 31 pixels on average. Unknown nodes are refined to 18,
12, 8, 6, 4 and finally 3 pixels. In total, 70,344 nodes are processed. In the end, 54 concrete nodes are unknown. & 0.34\\
level~4 & 30 nodes have only unknown parents. Two stay unknown. & 0.05\\
level~5 & No node has only unknown parents: the image is robust. & 0.04\\
\bottomrule
\end{tabular}
\end{table}

\section{Bounding Nodes from Python}\label{sec:python}

\Cref{fig:listing} calls the two reusable parts of \cref{sec:architecture} from Python. The first is the concretization kernel of \texttt{l0bound}. It takes the
coefficients and constants of a batch of affine forms, the input and its box, and a bit mask of the focus set of each node, and
returns the bound of \cref{eq:concretize} for every form. It does not matter how the affine forms were computed, and the node may also be the whole $\ell_0$ ball. The listing calls the kernel through the bounding engine, which adds the pruning and batching of \cref{sec:bounds}.
The second part is the generator of covering blocks, which turns indices into blocks on the GPU. Once the kernels are loaded, the call on the random nodes takes 0.12\,s on one H100 GPU.

\begin{figure}[h]
\footnotesize
\begin{verbatim}
net, data = get_network_and_dataset_utils("afc5", device="cuda")
images, labels = data.load_xy_from_csv()
x = images[12:13].cuda()
ball = L0BoundedInput(x.reshape(1, -1, 1), eps=5)   # at most 5 pixels
layers = SequentialAT.from_sequential(net, x)
engine = BoundingEngine(net, layers, ball, 4096, 4096)  # batch sizes
engine.adapt_target_images(x.reshape(1, -1, 1), int(labels[12]))

nodes = torch.rand(10000, 784).topk(88).indices.sort().values
proven = engine.bound_nodes(nodes, level=5)         # a verdict for each

cover = CoveringBlocks(q=9, m=5, t=5, chosen_indices=range(784))
for size, blocks in cover.blocks(range(1000)).items():  # grouped by size
    proven = engine.bound_nodes(blocks, level=5)
\end{verbatim}
\vspace*{-4mm}
\caption{Bounding nodes from Python, without the imports: 10,000 random nodes with 88 pixels each, and the first 1,000 blocks of a covering of all
sets of $t=5$ pixels, from the projective geometry of dimension $m=5$ over the field with $q=9$ elements.}
\label{fig:listing}
\end{figure}

\end{document}